\documentclass[letterpaper]{article} 
\usepackage[draft]{aaai2026}  
\usepackage{times}  
\usepackage{helvet}  
\usepackage{courier}  
\usepackage[hyphens]{url}  
\usepackage{graphicx} 
\usepackage{natbib}  
\usepackage{caption} 
\usepackage{algorithm}
\usepackage{algorithmic}

\usepackage{newfloat}
\usepackage{listings}
\DeclareCaptionStyle{ruled}{labelfont=normalfont,labelsep=colon,strut=off} 
\floatstyle{ruled}
\newfloat{listing}{tb}{lst}{}
\floatname{listing}{Listing}
\usepackage{amsmath}
\usepackage{mathtools}
\usepackage{amssymb}
\usepackage{amsthm}
\usepackage{stmaryrd}
\usepackage{graphicx}    
\usepackage{subcaption}  
\usepackage{caption}

\newtheorem{theorem}{Theorem} 
\newtheorem{remark}{Remark} 
\newtheorem{lemma}{Lemma} 
\usepackage{booktabs}
\usepackage{array}
\usepackage{enumitem}
\usepackage{graphicx} 
\usepackage{times}
\usepackage{notations}
\usepackage{mathtools,leftindex}
\usepackage{amsfonts}
\usepackage{microtype}
\usepackage{svg}
\usepackage{booktabs}  
\usepackage[utf8]{inputenc} 
\usepackage{hyperref}       
\usepackage{url}            
\usepackage{xcolor}         
\usepackage[utf8]{inputenc} 
\usepackage{url}            
\usepackage{nicefrac}       
\usepackage{xcolor}
\usepackage{mathtools}

\title{Best Arm Identification with Biased Contexts}
\author{
    James Cheshire,
    Stephan Clémençon
}
\affiliations{
    LTCI, Telecom Paris\\
    james.cheshire@telecom-paris.fr, stephan.clemencon@telecom-paris.fr

}

\usepackage{bibentry}

\begin{document}

\maketitle

\begin{abstract}
We study active mitigation of selection bias in statistical learning. That is sequential maximization over a set $\mathcal{A}$ of the expectation of a reward function $R(a,X)$ w.r.t. a r.v. $X$ drawn from a target distribution $P_T$ possibly different from the (supposedly dominating) source distribution $P_S$ under which rewards are observed. The importance function $dP_T/dP_S(x)$ with which the sequentially observed biased rewards should be ideally weighted being unknown in practice, auxiliary information is assumed to be available in the form of known moments of the target distribution $P_T$ for debiasing purposes. In the batch setting, this problem has already been studied and can be solved under certain conditions in two successive steps: 1) identify a weight function so as to approximate the moments 2) maximize the resulting (empirical version of the) weighted reward. In the active setting, if the problem boils down to identifying the best arm in a stochastic multi-armed bandit (MAB) model, the presence of selection bias strongly affects the complexity of the sequential optimization problem and requires the development of a new algorithmic approach, as we show here. In a fixed confidence setting, we introduce a novel notion of complexity, which accounts for the balance between arm evaluation and (parametric) weight function estimation, establish lower bounds and propose an algorithm proved to be near optimal. Theoretical guarantees are backed up by numerical results.
\end{abstract}
\section{Introduction}
\vspace{3pt}
The contextual stochastic multi-armed bandit (MAB) model has proved very useful to describe and analyze various sequential decision-making problems under uncertainty. It has applications in fields as varied as personalized medicine, on-line advertising retargeting or recommendation systems, for example. We consider the case of \textit{post action context}, the classic formulation of which stipulates that, at each round $t\geq 1$, after choosing an action or an arm $a_t$ from a finite arm set of size $K>0$, $\mathcal{A} = [K]$, one observes some information $x_t$, the \textit{context}, a random variable taking its values in a measurable space $\mathcal{X}$ with distribution $P$. The reward then depends both on the context $x$ and the chosen arm $a$ and is written $R(a,x)$ where $R:\mathcal{A}\times \mathcal{X}\to [0,1]$ is the reward function. Several versions of this generic model have been studied in the literature, also in the alternate setting where the context is observed before the learner chooses an arm, in order to understand the achievable bounds of regret minimization in this setting, see \citet{lattimore2020bandit} for an overview. More recently, the problem of best arm identification (BAI) for the contextual bandit has also been considered, see \citet{kato2021role, guan2018, deshmukh2020,qin2023}. In the case of BAI, the objective is to identify the arms that are solutions to the maximization problem,
\begin{equation}\label{eq:max_pb}
\max_{a\in \mathcal{A}}\mathbb{E}_{X \sim P}\left[R(a,X) \right]\;,
\end{equation}
in a fixed-confidence or fixed-budget setting. In this paper, we study best arm identification, in a fixed-confidence framework, by relaxing the assumption that the (source) distribution $P_S$ of the observed contexts $X$ is the same as that under which the learner is evaluated, the target distribution $P=P_T$. This is the classical covariate shift setting, in which the marginal distributions on $\cX$ change from source to target while the conditional distributions, i.e. the reward of an action given a context, remain the same. 
This problem is motivated by the fact that the data collected by modern sensors (\textit{e.g.} smartphone applications, web, social networks, IoT) are often not acquired in a controlled way and in many cases are not representative of the phenomenon under study. In the applications mentioned above, it is often the case that certain patient or user profiles, or certain conditions under which a system's performance is evaluated, may be over- or under-represented in the data observed. In medical datasets, for instance, certain sub populations are often over represented, see e.g. \citet{sudlow2015uk}. In facial recognition this problem is also well documented, see \textit{e.g.} \citet{wang2019racial}. 

Ignoring such a selection bias issue would naturally jeopardize the optimization problem \eqref{eq:max_pb}. Off-line statistical learning based on biased training data has received much attention in the machine-learning literature these last few years, the representativeness of the examples used to learn decision/prediction rules being at the heart of the guarantees for the generalization of methods based on regret or risk minimization, see \textit{e.g.} \citet{datashift_book_09}. Of course, this problem cannot be solved without auxiliary information. This may concern the underlying bias mechanism at work. Related works are far too numerous to be listed exhaustively but one may refer to \textit{e.g.} \citet{JMLR:v23:19-450} or \citet{li2020} when training data are subject to random censorship, to \citet{pmlr-v63-clemencon64} or \citet{Clem2017} in the case where examples are collected by means of a survey plan, to \citet{laforgue2019statistical} in the context of (known) biasing models. 

Alternatively, the auxiliary information may relate to the target distribution $P_T$ itself, assumed to be absolutely continuous w.r.t the distribution $P_S$ of the training examples, so that $\mathbb{E}_{X\sim P_T}[R(a,X)]=\mathbb{E}_{X \sim P_S}[g^*(X)\cdot R(a,X)]$ for all $a\in \mathcal{A}$ where $g^*(x)=(dP_T/dP_S)(x)$. It can take the form of a small sample composed of unbiased observations enabling direct estimation of the importance function $g^*$, as in \cite{huang2007correcting, sugiyama2007direct,sugiyama08}. Or it may be of macroscopic nature, in the spirit of calibration techniques (post-stratification) in survey sampling, see \textit{e.g.} \cite{deville2000}, consisting of supposedly known characteristics, $M\geq 1$ generalized moments typically, of the target population $P_T$:

$$M_l=\mathbb{E}_{P_T}[m_l(X)], \qquad (l = \{1,...,L\})$$ 
where the $m_l$'s are $L>0$, known real-valued $P_T$-integrable functions on $\mathcal{X}$. Because it covers many situations in practice, this is the framework we consider here. It has been studied in the off-line setting in \citet{pmlr-v139-bertail21a} from a semi-parametric perspective and, to the best of our knowledge, the present paper is the first to address statistical learning in presence of selection bias in an active setting, formulated here as a best arm identification problem with biased contexts, in which absolutely no observations distributed according to the target distribution $P_T$ are available. 

As we show in this article, the problem significantly differs from its off-line counterpart in that it cannot be optimally solved in two successive phases: 1) estimating first a weight function $\hat{g}(x)$ in a parametric class supposed to be rich enough to contain $g^*$ (or a reasonable approximant of the latter) by aligning with the known moments of $P_T$ with high probability: $\mathbb{E}_{P_S}[\hat{g}(X)\cdot m_l(X)]\approx M_l$ for $l=1,\; \ldots,\; M$, 2) solving an empirical version of the plug-in maximization problem $\max_{a\in \mathcal{A}}\mathbb{E}_{P_S}[\hat{g}(X)\cdot R(a,X)]$. To be optimal, such an approach would wish to balance the number of samples in each phase of the algorithm. However, to do this, with the length of each phase fixed in advance, would require knowledge of both the suboptimality gaps of the arms and also how the expectation $\mathbb{E}_{P_S}[g(X)\cdot m_l(X)]$ changes with $g$ across the parametric class. 



\subsection{Related Works}
The contextual armed bandit, in the case where the source distribution of the contexts $P_S$ differs to the one on which the learner is evaluated, $P_T$, has been recently studied under a \textit{transfer exponent assumption}. Such an assumption, first introduced in \citet{kpotufe2020}, is considered in the case where $ \cX =  \R^d$ and is as follows, 
$$\P_S(B(x,r)) \gtrsim r^\gamma \P_T(B(x,r))\;,$$
where $\gamma>0$, $B(x,r)$ is the $\ell_\infty$ ball of radius $r \in (0,1]$ centered at $x\in \mathcal{X}$. Essentially, when the transfer exponent $\gamma$ is small, areas with a large weighting under the target distribution $P_T$ will be sufficiently covered in the source distribution $P_S$. Contextual armed bandits, for regret minimisation have been studied under covariate shift with such a transfer exponent assumption. Specific settings have been considered where the learner interacts with the environment in two phases, where the first phase contexts are drawn from the source distribution and then from the target distribution in the second stage. In \citet{pmlr-v132-suk21a} the second phase, i.e. the covariate shift, is assumed to occur at some unknown change point, whereas in \citet{cai2024transfer} the learner is given a set of pre-labeled samples with contexts drawn from the source distribution at the start of the game, interacting solely with the target distribution from then on. The above works differ from our own on two points, that they consider regret minimisation as opposed to BAI and that the learner observes both samples from the source and target distribution. The later point puts the above works in the field of transfer learning.

The article is organized as follows. The probabilistic framework for active learning under selection bias we consider here is detailed in the section Background and Preliminaries, together with the main assumptions involved in the subsequent analysis. The {\sc \bia} algorithm for besT Arm identifiCaTion with bIased Contexts we propose and the specific notion of complexity we introduce to capture the nature of the sequential learning problem under study, are presented in the section Problem Complexity and Algorithm. The main theoretical results, revealing that the algorithm we propose is PAC($\delta$), providing an upper bound for its expected sampling time, as well as a lower bound showing its near optimality, are stated in the section Main Theoretical Results. In section Numerical Experiments, we illustrate the empirical performance of the {\sc \bia} algorithm and then in the Conclusion, outline some avenues for future research. Proofs and technical details are deferred to the Supplementary Material.

\section{Background and Preliminaries}\label{sec:background}
\vspace{3pt}
Here we describe in detail the contextually biased bandit framework that we analyze, theoretically and empirically, in the following sections. Here and throughout, by $\vert E\vert$ is meant the cardinality of any finite set $E$

\subsubsection{ Contextual finite-armed bandit model.} Let $\cA$ be the finite arm set of size $K>0$ and $\cX$ be the context set. For each arm $a\in \cA$ and context $x\in \cX$ we write $R(a,x)\in [0,1]$ for the reward associated to arm $a$ under context $x$. The learner plays a game of several rounds: at the beginning of each round $t$, the learner chooses arm $a_t$, the learner then observes a context $x_t \in \cX$, drawn from an unknown probability distribution $P_S$ on $\cX$. The learner then receives a noisy evaluation of the reward $R(a_t,x_t)$, namely
\begin{equation}
Y_t:=R(a_t,x_t)+\omega_t\;,
\end{equation}
where the noise $\omega_t \sim D$, follows some $1$-sub-Gaussian distribution $D$ (\textit{i.e.} $\mathbb{E}[\exp(u\omega_t)]\leq \exp(u/2)$ for all $u\in\mathbb{R}$), independent from the past contexts and arm choices. The $(\omega_t)$'s are supposed to form an i.i.d. sequence, as the $x_t$'s.

\subsubsection{Biased contexts.}  While contexts are drawn at each round according to the \textit{source distribution} $P_S$, the learner aims to maximise performance according to some unknown distribution $P_T$, different from $P_S$ and referred to as the \textit{target distribution}. Specifically, one defines the (supposedly unique) optimal arm as 
\begin{equation}\label{eq:opt_arm}
a^* := \max_{a \in \cA} \E_{X\sim P_T}[R(a,X)]\;,
\end{equation}
where $\E_{P_T}$ is the expectation under the target distribution. Once a sufficient amount of time has elapsed, chosen at the learner's discretion, the aim is to produce a prediction, $\ha$, of the optimal arm.

\subsubsection{Auxiliary macro-information.} Of course, the problem can only be solved if some auxiliary information on the target distribution $P_T$ is available. We assume that the latter is dominated by the source distribution $P_S$ and that the Radon-Nikodym derivative $g^*(x) :=(dP_T/dP_S)(x)$ between $P_S$ and $P_T$ belongs to a smooth, parameterised class of link functions. 

\begin{ass}\label{ass:1}
There exists a measurable function $g:[0,1]^d \times \cX \rightarrow \mathbb{R}_+$ such that, $$g^*(x) \in \{g(\;\cdot\;,\alpha) : \alpha \in [0,1]^d\}\;.$$ Furthermore, we assume that for all $\alpha \in [0,1]^d$, when centered, the random variables $D g(\alpha,X)_{X\sim P_S}$ and $g(\alpha,X)_{X\sim P_S}$ are 1-sub--gaussian. We also assume that there exists $\beta>0$ such that for all $x\in \cX$, $\alpha_1, \alpha_2\in [0,1]^d$,
$$|g(\alpha_1,x) - g(\alpha_2,x)| \leq \lVert\alpha_1 -\alpha_2\rVert_\infty^\beta\;.$$
\end{ass}

For $\alpha \in [0,1]^d$ and $a\in \cA$, we write $\mu_{a,\alpha}$ for the mean reward of arm $a$, assuming contexts are drawn according to the distribution with density  $g(\alpha,x)dP_S(x)$, that is,
$$\mu_{a,\alpha} := \E_{X\sim P_S}[g(\alpha,X)R(a,X)]\;.$$
We also write $\alpha^*$ for the optimal parameter providing the link function, that is, for all $x \in \cX$,
$$g(\alpha^*,x) = g^*(x)\;.$$

We assume that the auxiliary information available for debiasing consists of known generalized moments of the target distribution.

\begin{ass}\label{hyp:moments} There exist $L\geq 1$ real-valued $P_T$-integrable functions $m_1,\; \ldots,\; m_L$ with the following quantities known to the learner:  $M_l := \E_{P_T}[m_l(X)]$. For any $x\in\cX$ we write the vector $\underbar m(x) = (m_1(x),...,m_L(x))$, at each time step $t>0$, the learner observes $\underbar m(x_t)$ . 
We also assume that for all $x \in \cX$, $l\in [L]$, we have $\lvert m_l(x) \rvert < 1$.
\end{ass}

Note that while the learner observes the $\underbar m(x_t)$, the exact functions $m_l$ themselves, may not be made explicit to the learner, appearing as a black box.

\begin{remark}{\sc (On Assumption \ref{hyp:moments})}
Observe that Assumption \ref{hyp:moments} covers many practical situations. While data collected via certain modern modalities (\textit{e.g.} web applications) are notoriously subject to selection bias with possibly significant over/under-representation of certain segments of the population of interest,
population-level statistics (\textit{e.g.} socio-demographic features such as average salary, household composition, health status or life expectancy) are often available, see \textit{e.g.} the portal of the Office for National Statistics in the UK \textit{http://infuse.ukdataservice.ac.uk/}{InFuse} or the interface of the US Census Bureau \textit{https://www.census.gov/quickfacts/}{Quickfacts}. Such auxiliary information is commonly used to adjust estimates in surveys (calibration), and we propose here to use it for active learning purposes.
\end{remark}

\subsubsection{Class of problems}
Throughout the rest of the paper, we consider the arm and context sets $\cA,\cX$, the number of known generalised moments $L$ and the i.d.d. sequence of sub gaussian noise $\omega_t$ as fixed. A biased contextual bandit problem $\nu$ can then be defined as a tuple of the matrix of rewards $\left(R(a,x)\right)_{a\in \cA,x\in \cX}$ where $R(a,x)\in[0,1]$, distributions $P_T$, $P_S$ on the context set $\cX$, parameterised family of functions, $g(\;\cdot\;,\alpha)$ and $L\geq 1$ real-valued $P_T$-integrable functions. We write $\cB$ for the set of all problems $\nu = (\left(R(a,x)\right)_{a\in \cA,x\in \cX}, P_T,P_S,g,\underbar m)$, such that Assumptions \ref{ass:1} and \ref{hyp:moments} are satisfied. 

\subsubsection{Policies and fixed confidence regime} The way the learner interacts with the environment - i.e. their choice of arms and contexts to query, how many samples to draw in total and their estimated best arm, we term the \textit{policy} of the learner. We write $\cC$ for the set
 of all possible policies of the learner. For a policy $\pi \in \cC$ and problem $\nu \in \cB$ we denote random variable $\tau_\nu^\pi$ as the stopping time of policy $\pi$. We write $\ha_\nu^\pi$ for the arm outputted by policy $\pi$ on problem $\nu$. Where obvious we may drop the dependency on $\pi,\nu$ in the notation, referring to the arm outputted by the learner as simply $\ha$.
We write $\mathbb{P}_{\nu,\pi} $ as the distribution on all samples gathered by a policy $\pi$ on problem $\nu$. We similarly define the expectation $\mathbb{E}_{\nu,\pi}$, again, where obvious we may drop the dependency on $\pi,\nu$ in this notation.

For the duration of this paper we will work in the \textit{fixed confidence regime}. For a confidence level $\delta$, a policy $\pi$ is said to be PAC$(\delta)$, on the class of problems $\cB$, if, $\forall \nu \in \cB, \mathbb{P}_{\nu,\pi} [\ha^\pi_\nu  =  a^*] \geq 1- \delta$. The goal of the learner is to then obtain a PAC$(\delta)$ policy $\pi$, such that the total number of samples drawn, in the worst case, is minimised in either expectation or high probability. 

\subsubsection{ Toy example satisfying Assumptions \ref{ass:1} and \ref{hyp:moments}.}
Before continuing to our proposed algorithm and theoretical guarantees, let us consider a simple example of a problem satisfying Assumptions \ref{ass:1} and \ref{hyp:moments}, that can be easily related to many practical applications. Let us assume $\cX = [0,3]$, and let $P_T,P_S$ be variance 1 gaussian distributions, truncated to the interval $[0,3]$, with means $\mu_T$ and $\mu_S$ respectively. Set $L=1$ and let $m(x) = x$ with $\E_{P_T}[m(x)] = \mu_T$, that is, the expectation of the contexts, under the target distribution are known to the learner. The expectation of the contexts under the source distribution, however, remains unknown to the learner. The class of functions $\{g(\;\cdot\;,\alpha):\alpha \in [0,1]\}$ is then simply the set of Radon–Nikodym derivatives between a truncated gaussian of mean $\mu_T$ and mean $\alpha$, i.e. for $\alpha \in \mathbb{R}$,
$$g(x,\alpha) = \exp\left(\frac{ (\alpha-x)^2 - (\mu_T-x)^2 }{2}\right)\frac{\Phi(3-\mu_T)-\Phi(\mu_T)}{\Phi(3-\alpha)-\Phi(\alpha)}\;.$$
Where $\Phi$ is the c.d.f of a standard normal distribution. In this example we then have that $\alpha^* = \mu_S$. We see that to select the optimal arm under the target distribution, the learner must first estimate the expectation of the contexts under the source distribution. The number of samples required to do so optimally, i.e. maintaining a PAC$(\delta)$ guarantee in as few samples as possible, will depend upon the quantity $|\mu_T-\mu_S|$, unknown to the learner and necessitating the need for an adaptive approach. 

\begin{figure}
\centering
\includesvg[width=0.9\linewidth]{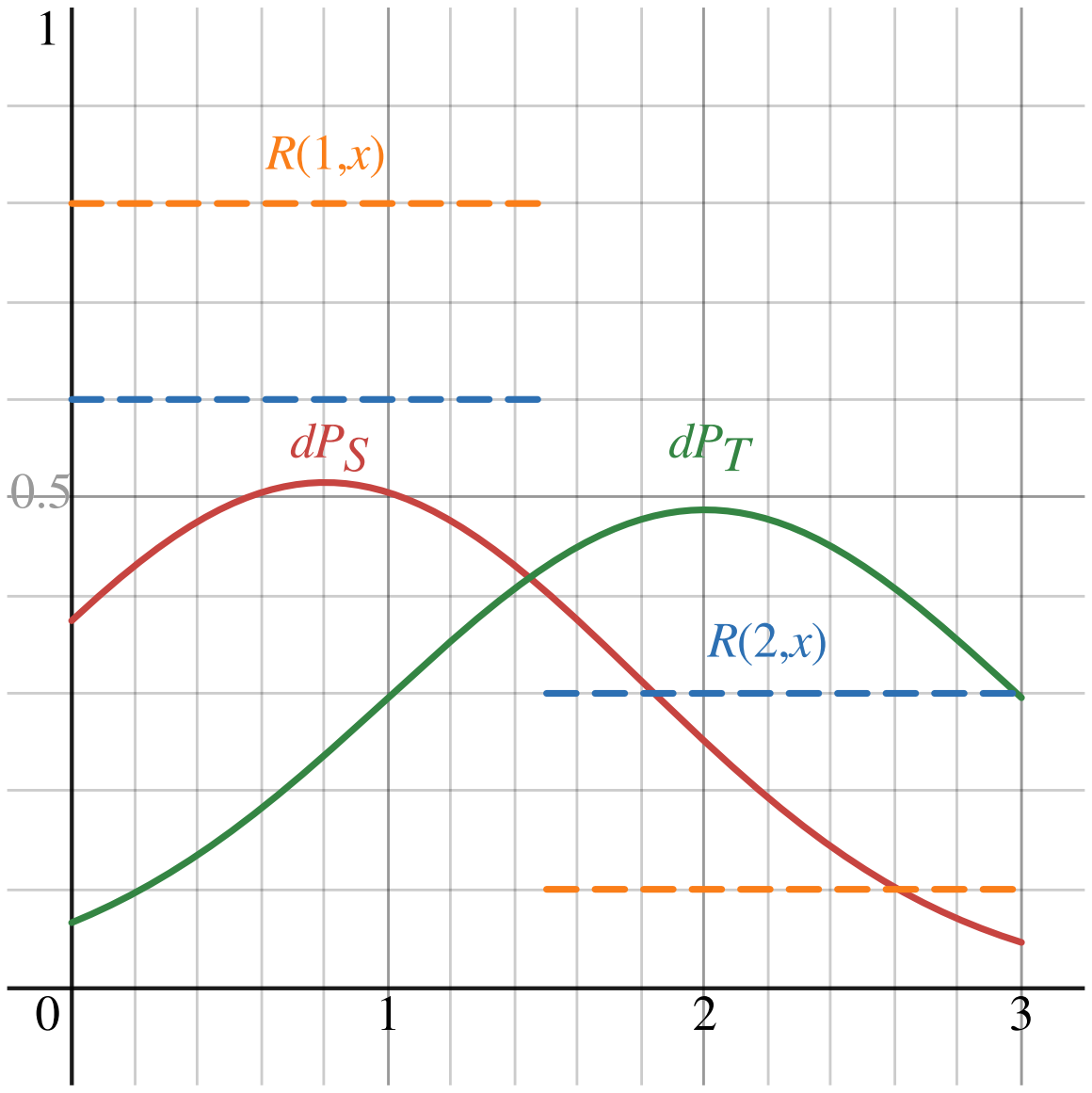}
\caption{The expected reward of the first and second arms across the contexts, are given in orange and blue respectively. The density of the distribution of the contexts under the source and target distribution are in red and green respectively.}
\label{fig:ill}
\end{figure}

An illustration of the above example can be seen in Figure \ref{fig:ill}. In Figure \ref{fig:ill} we consider a simple case with only two arms, where the expected reward of both arms, across the context set, are given by step functions, with $$R(1,x) = \begin{cases}
8/10 \quad \text{for }x\leq 3/2\\
1/10 \quad \text{else }
\end{cases}$$
and $$R(2,x) = \begin{cases}
6/10 \quad \text{for }x\leq 3/2\\
3/10 \quad \text{else }
\end{cases}\;.$$ 

By setting $\mu_S$ sufficiently bellow 3/2 and $\mu_T$ sufficiently above, one can easily ensure that $\E_{X\sim P_S}[R(1,X)] > \E_{X\sim P_S}[R(2,X)]$ and $\E_{X\sim P_T}[R(2,X)] > \E_{X\sim P_S}[R(1,X)]$, i.e., arm one outperforms arm two under the source distribution and vice versa on the target. Thus to correctly identify the optimal arm under the target distribution, the learner must first de-bias the contexts. 

\section{Problem Complexity and Algorithm}\label{sec:algorithm}

\vspace{3pt}
Here we introduce the quantities specific to the solving of the problem formulated in the previous section and describe the algorithm we propose based on them.

\subsection{Capturing the complexity of best arm identification with biased contexts}
We work in the problem dependent regime in that our results will depend upon features of the problem, e.g. the rewards $R(a,x)$ and the distributions $P_S$, $P_T$. With this in mind, given $\alpha \in [0,1]^d$ and arm $a\in\cA$ we define the following $\alpha$-sub-optimality gap,

$$\Delta_{\alpha,a} :=   \max_{b\in\cA}\mu_{b,\alpha}-\mu_{a,\alpha}\;.$$
We see $\Delta_{\alpha,a}$ is the sub-optimality gap of arm $a$, in the case where the contexts are drawn according to the distribution with density $g( \alpha,x)d P_S(x)$. For a $\alpha \in [0,1]^d$, we also define the gap,
$$\nabla_{\alpha} := \frac{1}{L}\sum_{l=1}^L|\eta_{\alpha,l} - M_l|\, ,$$
where $\eta_{\alpha,l} = \E_{X\sim P_S}[g( \alpha,X)m_l(X)]$. We see that for $\alpha \in [0,1]^d$, the gap $\nabla_\alpha$ is the average difference in the expectation of the functions $m_l$ under the distribution with density $g( \alpha,x)d P_S(x)$, and their expectation under the target distribution. The gap $\nabla_{\alpha}$ will essentially quantify how hard it is to distinguish $\alpha$ from the optimal parameter $\alpha^*$

An optimal learner will balance estimation of the arm means against estimation of the parameter $\alpha^*$, where $g(x,\alpha^*)$ is the link function between the distributions $P_S$ and $P_T$. Indeed, perfect recovery of $\alpha^*$ may not be necessary for perfect recovery of $a^*$. If the learner is confident that for some set $C \subset \cX$ and arm $\tilde a\in \cA$, the following two properties hold
$$\alpha^*  \in C\quad \text{and}\quad \forall \alpha \in C, \mu_{\tilde a,\alpha} \geq \mu_{a,\alpha}\;,$$ 
they can be confident $\tilde a = a^*$. With this in mind, for some problem $\nu \in \cB$ we now define the complexity term $H_{\nu}$ which essentially captures the balance between estimating $\alpha^*$ and $a^*$,


$$H_{\nu} := \inf_{h>0}\left\{h: \sum_{a \in \cA}\sup_{\alpha : \nabla_\alpha \leq h^{-1/2}}\left(\frac{1}{\Delta_{a,\alpha}^2 }\right)\leq h \right\}\;.$$
The sample complexity $H_{\nu}$ is chosen based on the following intuition, for some $\epsilon >0$, and $C_\epsilon = \{\alpha : \nabla_\alpha \leq \epsilon\}$, consider the two sub problems:
\begin{itemize}

    \item (1) Identify the subset of contexts $C_\epsilon$
    \item (2) Given $C_\epsilon$, identify an arm $\tilde a$ such that for all $\alpha \in C_\epsilon$, $\mu_{\tilde a,\alpha} = \max_{b\in \cA} \mu_{b,\alpha}$
\end{itemize}
One can solve the problem of BAI under biased contexts, for some $\epsilon >0$, by solving problem (1) and (2) in succession. Following standard thought in the bandit literature, the minimum number of samples required to solve problem (1) is of the order $\epsilon^{-2}$ and the minimum number of samples required to solve problem (2) is of the order $\sum_{a\neq a^*}\sup_{\alpha  \in C}\Delta_{a,\alpha}^{-2}$. The sample complexity $H_\nu$ is then the minimum number of samples such a two stage approach can hope to achieve, by optimising over $\epsilon$, to balance the terms: 
$$\epsilon^{-2} \quad \text{and} \quad \sum_{a\neq a^*}\sup_{\alpha : \nabla_{\alpha} \leq \epsilon}\Delta_{a,\alpha}^{-2}\;.$$
If $H_{\nu}$ were known in advance, one could employ such a two stage approach, to first estimate $\alpha^*$ and then $a^*$, using roughly $H_{\nu}$ samples in each stage. However, $H_{\nu}$ is unknown, necessitating our adaptive approach. With the above definition in hand, we now define the ``true" sub-optimality gap of arm $a$ as,
$$\Delta_{a} := \inf_{\alpha : \nabla_\alpha \leq H_{\nu}^{-1/2} } \Delta_{a,\alpha}\;.$$

\subsubsection{Performance of naive two stage approach}
Consider a fixed budget two stage algorithm i.e. Algorithm 3, which first estimates the optimal $\alpha : g(\alpha,x) = g^*(x)$ with half it's budget, and then estimates the optimal arm with the remaining half. If the budget in said approach is of the order $H_{\nu}$ then we can expect such an algorithm to match the performance of our own, \bia. However, the value $H_{\nu}$ is dependent upon the $\mu_{a,\alpha}$ and $\eta_\alpha$, which are assumed to be unknown to the learner. As an alternative, one could run such a two stage approach iteratively, doubling the allocated budget at each time step. Theoretically, such a strategy can expect to iterate over the two stage approach roughly $\log\left(H_{\nu}\right)$ times. To ensure the algorithm does not stop prematurely one would need to increase the total number of samples drawn, leading to an additional $\log\left(H_{\nu}\right)$ term in the upper bound on expected sampling time. Further draw backs of such an approach would be poor experimental performance due to repeated splitting of budget and a less simple algorithm. 

\subsection{The \bia algorithm}

The \bia algorithm runs across several rounds. For each round $t$ we maintain a active set of parameters $G_t \subset [0,1]^d$ and a active set of actions $A_t\subset \cA$. During phase 1 of each round $t$, each arm remaining in $A_t$ is sampled 
$$D_t := \lceil c\log(t\epsilon_t^{-d/\beta}/\delta)2^t\rceil$$
times with contexts drawn at random from the reservoir, where $\epsilon_t = 2^{-t/2}$ and $c > 0$ is an absolute constant, specified in the Appendix. For each arm $a \in A_t$ we write $(x_{a,s}^t)_{s <D_t}$ for the contexts drawn while sampling arm $a$ in phase 1 of round $t$. Similarly we write $(Y_{a,s}^t)_{s \leq D_t}$ for the samples drawn from arm $a$, when sampling it in phase 1 of round $t$. For $\alpha \in [0,1]^d$, we now let $\hmu_{a,\alpha}^t$ denote the empirical mean of arm $a$, calculated on samples drawn in phase 1 of round $t$, transformed via the contexts through the function $g(\alpha,x)$, i.e. 
$$\hmu_{a,\alpha}^t := \frac{1}{D_t}\sum_{s=1}^{D_t} g(\alpha,x_{a,s}^t)Y_{a,s}^t\,.$$
 We also write $\hDelta_{a,t}$ for the empirical gap of arm $a$ in round $t$, defined as follows,
$$\hDelta_{a,t} := \min_{\alpha \in G_t}|\hmu_{a,\alpha}^t - \max_{b \in A_t}\hmu_{b,\alpha}^t|\;.$$
In Phase 2 of round $t$, the \bia algorithm draws an additional $D_t|A_t|$ contexts from the reservoir, from which it generates, for each $\alpha \in G_t$, $l \in [L]$ an estimate of $\eta_{\alpha,l}$. We write $(\tilde x^t_s)_{s<D_t|A_t|}$ for the contexts drawn from the reservoir in phase 2. Let $\heta_{\alpha,l}^t$ denote the corresponding empirical mean of $\eta_{\alpha,l}$ i.e. 
$$
\heta_{\alpha,l}^t := \frac{1}{D_t|A_t|}\sum_s g(\alpha, \tilde x_s^t) m_l(\tilde x_s^t) \;.  
$$
We then write $\hnabla_{a,\alpha}$ for the empirical gap, calculated as follows, 
$$\hnabla_{\alpha,t}  := \frac{1}{L} \sum_{l=1}^L|\heta_{\alpha,l}^t - M_l|\;.$$

The \bia algorithm is an elimination algorithm, in that round by round we eliminate both arms and parameters from the active sets $A_t$ and $G_t$ respectively. We eliminate arms and parameters when their empirical gaps, $\hDelta_{a,t}$ and $\hnabla_{\alpha,t}$ respectively, are above a certain tolerance. Our tolerance level for eliminating both arms and parameters decreases with time $t$. At the end of round $t$ an arm $a\in A_t$ is eliminated if $\hDelta_{a,t} \geq \epsilon_t$. A parameter $\alpha$ is eliminated if $\hnabla_{\alpha,t} \geq \frac{\epsilon_t}{\sqrt{|A_t|}}$. By having the tolerance $\epsilon_t$ start high and then decrease over time, we ensure that \bia only eliminates arms from the active set when it is confident they are sub optimal on all remaining $\alpha$ in the active parameter set $G_t$. Similarly, alphas are eliminated from $G_t$ only when we are confident that they are not the optimal parameter $\alpha^*$, such that $g(\alpha^*,x)$, provides the link function between the source and target distributions. The reason we more readily eliminate parameters, compared to arms, is that the gaps $\hnabla_{\alpha,t}$ have been estimated with more samples, and we are thus more confident in our estimation. 
\begin{algorithm}[H]
    \caption{\texttt{\bia}\label{alg:bi}}
\begin{algorithmic}[1]
\STATE {\bf Initialise:} $A_1 = \cA$, $G_1 = [0,1]^d$, $t=1$
\WHILE{$|A_t| > 1$}
\STATE Phase 1: Sample each arm in $A_t$, $D_t$ times, with contexts drawn from $\cX$. 
\STATE Phase 2: Draw $D_t|A_t|$ contexts from $\cX$.
\STATE Remove all arms $a : \hDelta_{a,t} \geq \epsilon_t$ from $A_t$
\STATE Remove all $\alpha : \hnabla_{\alpha,t} \geq \frac{\epsilon_t}{\sqrt{|A_t|}}$ from $G_t$
\STATE $t = t +1$
\ENDWHILE
\RETURN $\ha \in A_t$
\end{algorithmic}
\end{algorithm}
Note that the \bia takes the smoothness parameter $\beta$ as input ($D_t$ depends on $\beta$) and thus we must assume $\beta$ is known to the learner. However, as $\beta$ only appears in the log term of our upper bound of \ref{thm:samp}, in practice a loose lower bound on $\beta$ can be used.
\subsubsection{Computational feasibility of \bia}
The reader will note that our algorithm \bia requires at each round $t$ to calculate $\hnabla_{\alpha,t}$ for all $\alpha \in [0,1]^d$. While this step does not require the learner to draw new samples, thereby having no effect on the total sampling time, it is potentially computationally unfeasible in practice. With this in mind we propose the algorithm \biaplus, which mirrors the algorithm \bia aside from one key difference. Instead of calculating $\hnabla_{\alpha,t}$ for all $\alpha \in G_t$ at each round $t$, we only calculate $\hnabla_{\alpha,t}$ for $\alpha \in \cE_d(\epsilon_t^{1/\beta})$, where for $\epsilon > 0$ we denote $\cE_d(\epsilon)$ the $\epsilon$-net on $[0,1]^d$. 
\begin{algorithm}[H]
    \caption{\texttt{\bia+}\label{alg:biplus}}
\begin{algorithmic}[1]
\STATE {\bf Initialise:} $A_1 = \cA$, $G_1 = [0,1]^d$, $t=1$
\WHILE{$|A_t| > 1$}
\STATE Phase 1: Sample each arm in $A_t$, $D_t$ times, with contexts drawn from $\cX$. 
\STATE Phase 2: Draw $D_t$ contexts from $\cX$. 
\STATE Remove all arms $a : \hDelta_{a,t} \geq \epsilon_t$ from $A_t$
\STATE For all $\alpha \in \cE_d(\epsilon_t^{1/{\beta}})$, if $\alpha : \hnabla_{\alpha,t} \geq \frac{\epsilon_t}{\sqrt{|A_t|}}$, remove $\{\tilde\alpha : \lVert \alpha - \tilde \alpha  \rVert \leq \epsilon_t\}$ from $G_t$
\STATE $t = t +1$
\ENDWHILE
\RETURN $\ha \in A_t$
\end{algorithmic}
\end{algorithm}

\section{Main Theoretical Results}\label{sec:main}
\vspace{3pt}

Upper bounds on the sampling time of \bia and \biaplus will be given under high probability. To provide upper bounds on the expected sampling time a variant of \bia must be used, that never completely eliminates arms. The variant \bialucb is presented in the Appendix and is a modification of the LUCB algorithm of \citet{kalyanakrishnan2012pac}. In the following theorem we demonstrate that, in the case where Assumptions \ref{ass:1} and \ref{hyp:moments} hold, our algorithms, \bia, \bialucb and \biaplus, are PAC$(\delta)$, that is, they will return the optimal arm with probability greater than $1-\delta$. The proof can be found in the Appendix.

\begin{theorem}\label{thm:pac}
Let $\delta >0$, for all problems $\nu \in\cB$, upon execution of either \bia, \bialucb or \biaplus with output $\hat a$, we have that,
$$\P_\nu\left(\ha = a^*\right) \geq 1-\delta\;.$$

\end{theorem}
Note that via definition of $H_{\nu}$ we have that $H_{\nu}\leq 2\sum_{a\in\cA}(\Delta_a^{-2})$. In the following theorem we provide an upper bound on the sampling time of our $\bia$ and $\biaplus$ algorithms with high probability. The proof can be found in the Appendix.
\begin{theorem}\label{thm:samp}
Let $\delta >0$, for all problems $\nu \in\cB$, upon execution of $\bia$ and $\biaplus$, with probability greater than $1-\delta$ we have that,
$$\tau_\nu \leq c'H_\nu \min_{a\in \cA}\log(c''\Delta_a^{-2}\log(\Delta_a^{-2})/\delta)\;,$$
where $c'>0, c''>0$ are absolute constants. 

\end{theorem}
In the following theorem we provide an upper bound on the expected sampling time of our \bialucb algorithm. The proof can be found in the Appendix.
\begin{theorem}\label{thm:lucb}
For all problems $\nu \in\cB$, upon execution of \bialucb we have that,
$$\E[\tau_\nu] \leq c'H_\nu\log(c''H_\nu/\delta)\;,$$
where $c'>0, c''>0$ are absolute constants. 

\end{theorem}
The upper bound in Theorem \ref{thm:samp} applies to both \bia and \biaplus, showing that the learner essentially pays no cost for ensuring their approach is computationally feasible. 
\subsubsection{Comparison to classic fixed confidence best arm identification} In classical best arm identification, without the presence of contextual information, the sub optimality gap of an arm $a$ is simply $\tilde\Delta_a =\mu^*- \mu_a$, where $\mu_a$ is the mean reward of the $a$th arm and $\mu^*$ is the maximum of the arm means. The state of the art rate for fixed confidence best arm identification, in the standard multi armed bandit, is of the order $\sum(1/\tilde\Delta_a^2)\log (\sum 1/\tilde\Delta_a^2)$, achieved by the LUCB algorithm of \citet{kalyanakrishnan2012pac} - see \citet{jourdan2023varepsilon,garivier2016optimal} for state of the art bounds in the asymptotic regime. In our setting, in the case where the order of the number of samples needed to recover $\alpha^*$ is equal to the order of the number of samples needed to solve the maximisation problem: 
$$\max_{a\in \mathcal{A}}\mathbb{E}_{X \sim P_T}[ R(a,X)]\;,$$
i.e. $\sum_{a \in \cA}\Delta_{a,\alpha^*}^{-2}\approx  H_\nu$,
our upper bound becomes approximately $\sum\Delta_{a,\alpha^*}^{-2} \log(\Delta_{a,\alpha^*}^{-2})$. This would then be of the same order as the state of the art bound for the classical best arm identification setting, in the case where the learner is given access to the distribution $P_T$ directly. Essentially, this means that, in the case where the contexts can be very easily de-biased, our approach does not pay any significant additional cost compared to classical strategies.

\subsubsection{Lower bound}
In the following theorem we provide a lower bound on the expected sampling time of any PAC$(\delta)$ algorithm. The proof can be found in Appendix.
\begin{theorem}\label{thm:lb}
Let $0<\delta<1/8$, $\tilde H> c|\cA|$, where $c>0$ is an absolute constant. For any algorithm $\pi$ with output $\ha$ such that, for all $\nu\in\cB$,
$$\P_\nu^\pi(\ha \neq a^*) \leq \delta\;,$$
there exist a problem $\tilde \nu\in\cB$ with $H_{\tilde \nu} = \tilde H$, such that the expected sampling time of said algorithm is lower bounded by, $c' H_{\tilde \nu}$ where $c'>0$ is an absolute constant. 

\end{theorem}

Note that our upper bound of Theorem \ref{thm:lucb} matches that of the above lower bound, Theorem \ref{thm:lb}, up to log terms. 

\section{Illustrative Numerical Experiments}\label{sec:num}
\vspace{3pt}
In this section we provide illustrative numerical experiments to evaluate the empirical performance of the \bia algorithm on a toy problem. As a competitor we will consider a fixed budget two stage algorithm, Algorithm \ref{alg:two}, which first estimates the optimal $\alpha : g(\alpha,x) = g^*(x)$ with half it's budget, and then estimates the optimal arm with the remaining half. 
\begin{figure}[h]
\begin{minipage}[b]{0.9\linewidth}
\centering
\includegraphics[width=0.9\linewidth]{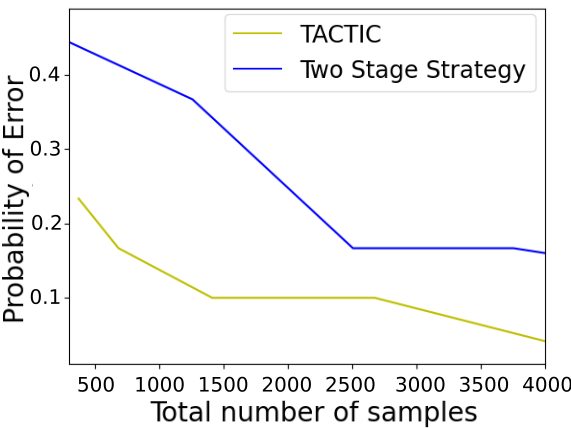}
\end{minipage}
\begin{minipage}[b]{0.92\linewidth}
\centering
\includegraphics[width=0.95\linewidth]{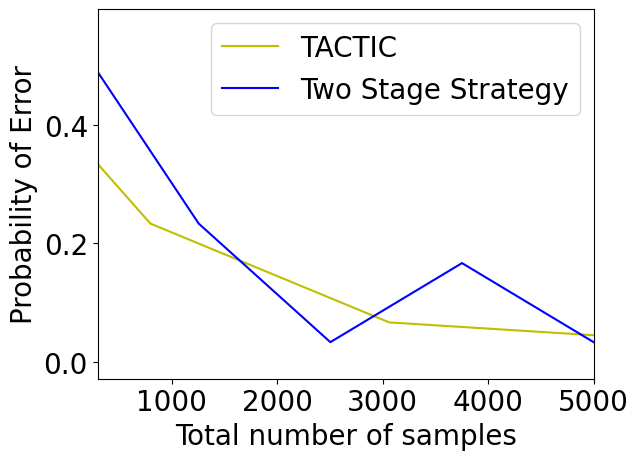}
\end{minipage}
\caption{Empirical performance of \bia  and Algorithm \ref{alg:two}, on scenarios 1 and 2, top and bottom respectively, estimated via 50 Monte Carlo simulations}
\label{fig:scenario}
\end{figure} 

The setting we consider is as follows: we set the number of arms equal to $10$, i.e. $K = [10]$. The space of contexts $\cX$ is set equal to the interval $[0,1]$ with the source distribution $P_S$ being uniform across the context set. Whereas in the theoretical analysis the parameter space for the function $g(\alpha,\,\cdot\,)$ is assumed to be $[0,1]^d$, in the interest of ease of computation we restrict to a finite parameter space where in scenario 1, $\alpha$ takes values in  $\{0.1,0.9\}$ and in scenario 2, $\alpha$ takes values $\{0.1,0.3,0.5,0.7,0.9\}$. In each scenario, the optimal parameter $\alpha^*$ is selected at random from the range of possible values for $\alpha$. We then define $g(\alpha,x) = \frac{\psi(x-\alpha)}{\Phi(1-\alpha) - \Phi(-\alpha)}$, where $\psi$ and $\Phi$ are the density and c.d.f of a standard normal distribution respectively, that is $g(\alpha,x)$ is the density of a normal distribution, truncated to the $[0,1]$ interval. We see that, in this setting, the target distribution $P_T$ will be a standard normal distribution, with mean $\alpha^*$, truncated to the $[0,1]$ interval. In both scenario 1 and 2, the rewards are such that for arm $a$, 
$$R(a,x) = \begin{cases}5\qquad \, &\mathrm{if}\, x \in [(a-1)/10,a/10)\;.\\
1  &\mathrm{else} \end{cases}$$

In this setup, for differing arms $a$, the $\argmax(\mu_{a,\alpha})$ can return a differing $\alpha$ and to uncover the optimal arm the learner must first identify $\alpha^* : g(\alpha^*,x) = g^*(x)$. We can expect the two phase strategy of Algorithm \ref{alg:two}, to perform poorly in the case where the difficulty in identifying $\alpha^*$ is disproportionate to the difficulty in identifying the optimal arm. Our experimental results appear to back up this intuition, \bia clearly outperforms the two stage strategy on scenario 1, where identifying $\alpha^*$ is relatively easy, compared to identifying the optimal arm, while in scenario 2 the performance of the algorithms is much closer, with neither of the two strategies showing a clear improvement in performance over the other.

We now explicitly state the two stage strategy, used as a competitor for our \bia algorithm, we define $\hnabla_{\alpha,t}$ and $\hmu_{a,\alpha }^t$ as previously.
\begin{algorithm}[H]
    \caption{\texttt{Two Stage Strategy}\label{alg:two}}
\begin{algorithmic}[1]
\STATE {\bf Input:} Budget $T$
\STATE Phase 1: Sample each arm in $\cA$, $T/2K$ times, with contexts drawn at random from the reservoir. 
\STATE Phase 2: Draw $T/2$ contexts from the reservoir. Let $\hat \alpha = \argmin \hnabla_{\alpha,t}$
\RETURN $\ha = \argmin \hmu_{a,\hat \alpha}^t$
\end{algorithmic}
\end{algorithm}

\section{Conclusion and Perspectives}\label{sec:conclusion} 
\vspace{3pt}

To the best of our knowledge, this work is the first to consider best arm identification in a contextual bandit model where the learner receives no samples from the target distribution $P_T$, against which they will be evaluated. We approach the problem in a general setting where the learner has access to auxiliary information to be used in debiasing the source distribution. Specifically the learner has access to known generalised moments of the target distribution. In this setting we classify the problem complexity as a tradeoff between estimating the optimal link function between the source and target distribution and estimating the arm means themselves. We provide an algorithm \bia, shown to return the optimal arm with probability greater than $1-\delta$ in all instances, with an upper bound on its expected sampling time. We also demonstrate a lower bound matching up to log terms. 

This initial work highlights several interesting open questions. Firstly, it is more common in contextual bandits, including contextual bandit setups for transfer learning, to consider the problem of cumulative regret minimisation as opposed to best arm identification. A natural question is to then consider the problem of regret minimisation in our setting. However, we believe a slight reformulation of the problem may be necessary, as otherwise the learner may inevitably pay linear regret due to the time taken to estimate the contexts.

In this paper we make no attempt to be adaptive to the functions $m_1,\; \ldots,\; m_L$, essentially assuming a worse case situation where the most informative approach is to simply average over $m_1,\; \ldots,\; m_L$ when estimating the optimal parameter function $\alpha^*$. In practical situations however, it may often be the case that some functions within the set are far more informative than others, or indeed some composite of the $m_l$s is the most efficient way to estimate $\alpha^*$. 

It is also worth considering the necessity of the smoothness constraint of Assumption \ref{hyp:moments}. It may be feasible to consider a more natural assumption on the class of functions $g(\alpha,x)m(x)$, i.e. a unimodal or log concave assumption. 

Our experimental section is purely illustrative, a more thorough evaluation of the empirical performance of the \bia algorithm, relative to natural competitors remains a task for future work.

\section{Acknowledgments}
\vspace{3pt}
The work of J.~Cheshire is supported by the FMJH, ANR-22-EXES-0013. 

\bibliography{references}
\onecolumn

\appendix
\section{The \bialucb algorithm}
The \bialucb algorithm is an adaptation of the LUCB algorithm \cite{kalyanakrishnan2012pac} to our biased contextual setting. The algorithm progresses in rounds, where in each round the algorithm draws a context (phase 1) and samples 2 arms (phase 2). As with \bia, \bialucb maintains estimates of each arm's mean reward, for each context $\alpha$. For $i\in \cA$, let $\hmu_{i,\alpha}^t$ be the empirical mean of $\mu_{i,\alpha}$ calculated on all samples drawn during phase 2, from arm $i$, up to round $t$. In round $t$, let $N_i(t)$ be the number of times arm $i$ has been sampled, during phase 2, up to round $t$ and define the confidence radius
\[
\beta(i,t)=\sqrt{\frac{1}{2N_i(t)}
  \log\left(\frac{8Kt^4}{\delta}\right)}.
\]
\bialucb also maintains estimates of the $\nabla_\alpha$ and $\eta_\alpha$, where $\hnabla_{\alpha,t}$ and $\heta_\alpha^t$ are the empirical estimates of $\nabla_\alpha, \eta_\alpha$, respectively, calculated on all samples drawn during phase 1, in the rounds up to round $t$. At the end of phase 2, $G_t$ is updated be removing all $\alpha$ such that the empirical gap $\hnabla_{\alpha,t}$ is above the threshold $\sqrt{\frac{\log(t^4)}{t}}$. 

During phase 2 of each round, two arms are sampled, arm $b_t$, chosen as the arm with highest minimum empirical mean, with the mininum taken across all $\alpha \in G_t$ and an alternate arm whose has the highest maximum upper confidence bound relative to the empirical mean of $b_t$, with the maximum taken across all $\alpha \in G_t$. The algorithm terminates when there exists a clearly preferred arm, such that it's confidence interval and those of all other arms are not intersecting, for all $\alpha \in G_t$. 

\begin{algorithm}[H]
    \caption{\texttt{\bialucb}\label{alg:bilucb}}
\begin{algorithmic}[1]
\STATE {\bf Initialise:} $A_1 = \cA$, $G_1 = [0,1]^d$, $t=1$
\WHILE{$\argmax_{k\in \cA} \min_{\alpha \in G_t}\min_{i\neq k}(\hmu_{\alpha,k} - \hmu_{\alpha,i} - \beta(i,t)-\beta(k,t)) \leq 0$}

\STATE Phase 1: Draw an additional context from $\cX$.
\STATE Update $G_{t-1}$ to $G_t$, by removing all $\alpha : \hnabla_{\alpha,t} \geq t^{-1/2}\log(t^4)^{-1/2}$.
\STATE Phase 2: Sample arm $b_t = \argmax_{i\in[K]}\min_{\alpha \in G_t} \hmu_{i,\alpha}$
\STATE Sample arm $\argmax_{k\neq b_t}\max_{\alpha \in G_t} \left\{\hmu_{k,\alpha} - \hmu_{b_t,\alpha} + \beta(N_k(t),t)\right\}$ 
\STATE $t = t+1$
\ENDWHILE
\RETURN $\argmax_{k\in \cA} \min_{\alpha \in G_t}\hmu_{\alpha,k} $
\end{algorithmic}
\end{algorithm}
\section{Proof of Upper Bounds}\label{app:UB}

\subsection{Proof of Theorem \ref{thm:pac}}
\begin{proof}[Proof of Theorem \ref{thm:pac}]
We will first demonstrate that \bia is PAC$(\delta)$.
\paragraph{Part 1:\bia}
We will consider the events,
$$\xi_t := \{ \forall \alpha \in G_t,|\hnabla_{\alpha,t}- \nabla_{\alpha}|\leq \epsilon_t/(2\sqrt{K})\}\;,
$$
and
$$\cG_{t} := \{ \forall \alpha \in G_t, \forall a \in A_t, |\hmu_{a,\alpha}^t - \mu_{a,\alpha} | \leq \epsilon_t/2\}\;.
$$
We see that via action of the algorithm, on the intersection of events $\bigcap_{t<\infty} \{\cG_{t} \cap \xi_{t}\}$ the algorithm is guaranteed to return an optimal arm. We will upper bound the probability of the complement of the aforementioned event, that is we will upper bound: $\P\left(\cup_{t = K+1}^\infty \{(\cG_{t})^c\cup(\xi_{t})^c\}\right)$. As no arms can be eliminated until all arms have been sampled at least once, we need only consider $t>K$. We will not work with the above events directly, rather modified events, defined on the net $\cE_1(\epsilon_t^{-1}/8)$:

$$\tilde \xi_t := \{ \forall \alpha \in G_t\cap \cE(\epsilon_t/(8\sqrt{K})),|\hnabla_{\alpha,t}- \nabla_{\alpha}|\leq \epsilon_t/(\sqrt{K}4)\}\;,
$$
and
$$\tilde \cG_{t} := \{ \forall \alpha \in G_t\cap \cE(\epsilon_t/8), \forall a \in \cA_t, |\hmu_{a,\alpha}^t - \mu_{a,\alpha} | \leq \epsilon_t/4\}\;.
$$

Via the same reasoning as in the proof of Theorem \ref{thm:samp} we have that,
\begin{equation}\label{eq:cont}
\{\tilde \xi_t \cap \tilde \cG_t\} \subset \{\xi_t \cap \cG_t\}
\end{equation}

As in round $t$, each arm is sampled $D_t = \lceil c\log(t^4\epsilon_t^{-1}/\delta)2^t\rceil$ times, via a union bound, sub gaussian concentration, Assumption \ref{ass:1} and Equation \eqref{eq:cont}, we have 
$$ \P\left((\tilde\xi_t)^c\right)\leq \frac{8\sqrt{K}}{\epsilon_t}\exp\left(-c\log(t^3\epsilon_t^{-1}/\delta)\right) \leq \frac{8\delta}{ct^2}\;,$$
and 
$$ \P\left((\tilde\cG_{t})^c\right)\leq \frac{8K}{\epsilon_t}\exp\left(-c\log(t^3\epsilon_t^{-1}/\delta)\right) \leq \frac{8\delta}{ct^2}\;,$$
which gives
$$ \P\left((\xi_t)^c\cup(\cG_{t})^c\right) \leq  \P\left((\tilde\xi_t)^c\cup(\tilde\cG_{t})^c\right)\leq \frac{4\delta}{ct^2}\;,$$
then,
 
$$\P\left(\bigcup_{t=K+1}^\infty\left\{ (\xi_t)^c\cup(\cG_{t})^c\right\}\right)\leq \sum_{t= K+1}^\infty \P\left((\cG_{a,t}^1)^c\cup(\cG_{t})^c\right) \leq \sum_{t= K+1}^\infty\frac{4\delta}{ct^2}\leq \delta \;.$$
assuming that $c$, the constant term in the definition of $D_t$, is such that $c \geq \sum_{K+1}^\infty \frac{16}{t^2} \leq \frac{16\pi^2}{6}$. We now turn our attention to \bialucb.
\paragraph{Step 2:\bialucb}
For \bialucb, redefine the events 
$$\cG_t := \{\forall \alpha \in G_t, \forall a\in \cA, |\hmu_{a,\alpha}^t - \mu_{a,\alpha}| \leq \beta(a,N_k(t))\}$$
and
$$\xi_{t} := \left\{ \forall \alpha \in G_t,|\hnabla_{\alpha,t}- \nabla_{\alpha}|\leq \sqrt{\frac{\log(t^4)}{4t}}\right\}\;,
$$
We see that via action of the \bialucb, on the intersection of events $\bigcap_{t<\infty} \{\cG_{t} \cap \cG_{t}\}$ the algorithm is guaranteed to return an optimal arm. Via similar reasoning to that used in step 1, we can show that, 
$$\P\left((\xi_t)^c\cup(\cG_{t})^c\right) \leq  \frac{\delta}{ct^2}\;,$$
for some $c\leq \sum_{t=0}^\infty t^{-2}$ and thus  $\bigcap_{t<\infty} \left(\cG_{t} \cap \xi_{t} \right)\leq \delta$. 

Combination of steps 1 and 2 then provides the result. 
\end{proof}

\subsection{Proof of Theorem \ref{thm:samp}}
\begin{proof}[Proof of Theorem \ref{thm:samp}]
For \bia, define the events
$$\xi_{t} := \{ \forall \alpha \in G_t,|\hnabla_{\alpha,t}- \nabla_{\alpha}|\leq H_{\nu}^{-1/2}/2\}\;,
$$
and
$$\cG_{a,t} := \{ \forall \alpha \in G_t, \forall b \in A_t, |\hmu_{b,\alpha}^t - \mu_{b,\alpha} | \leq \Delta_a/2\}\;.
$$
we see that on $\xi_t \cap \cG_{a,t}\cap\{a^* \in A_t\}$ arm $a$ is removed from $A_t$ in round $t$. Fix
$$T_0^a := \min\left(t : 2^t \geq \left(\frac{1}{\Delta_a^2\wedge K /H_{\nu}}\right)\right)\;.$$ 
we aim to upper bound the probability of $(\xi_t)^c\cup (\cG_{a,t})^c$. First let us consider $(\xi_t)^c$.
 Define the event 

$$\tilde\xi_{t} := \{ \forall \alpha \in\{ G_t \cap \cE_1(H_\nu^{-1/2}/8)\},|\heta_{\alpha}^t- \eta_{\alpha}|\leq H_\nu^{-1/2}/4\}\;.
$$
Via the smoothness constraint of Assumption \ref{ass:1} and the fact that we assume $|m(x)| \leq 1$, we have that for all $\alpha \in G_t$, there exists $\tilde \alpha \in \cE_1(H_\nu^{-1/2}/8)$ such that the following holds,  
\begin{equation}
 |\heta_{\alpha}^t - \heta_{\tilde\alpha}^t| \vee |\eta_{\alpha} - \eta_{\tilde\alpha}| \leq H_\nu^{-1/2} /8
\end{equation}
and thus 
$$|\heta_{\alpha}^t - \eta_{\alpha}| \leq |\heta_{\tilde \alpha}^t - \eta_{\tilde\alpha}| + H_\nu^{-1/2}/4$$
and on event $\tilde \xi_t$ we have
$$|\heta_{\alpha}^t - \eta_{\alpha}| \leq H_\nu^{-1/2}\;.$$
Via the reverse triangle inequality,
\begin{equation}
 |\hnabla_{\alpha,t} - \nabla_\alpha| = \big\lvert |\heta_{\alpha,1}^t - M_1| - |\eta_\alpha - M_1| \big\rvert \leq |\heta_{\alpha}^t - \eta_{\alpha}|\;.   
\end{equation}

and thus $\P\left((\xi_t)^c\right) \leq \P\left((\tilde\xi_t)^c\right)$. It remains to remark that, under Assumption \ref{ass:1}, and due to the fact that in Assumption \ref{hyp:moments}, we assume $|m(x)|\leq1$, via sub gaussian concentration and a union bound, for $t \geq T_0$ we have,
\begin{equation}\label{eq:lucbxi}
\P\left((\tilde\xi_t)^c\right) \leq 8H_\nu^{1/2}\exp\left(c\log(t2^{-t}/\delta)\right) \leq \frac{\delta}{2K}\;.    
\end{equation}
assuming the constant $c>0$ in the definition of $T_0$ is chosen sufficiently high. Using the same reasoning as above we have also that for $t \geq T_0$,
$$\P\left((\cG_{a,t})^c\right) \leq \frac{\delta}{2K}
$$    
and thus $\sum_{a\in [K]}\P\left((\xi_t)^c\cup (\cG_{a,t})^c\right) \leq \delta$. In combination with Theorem \ref{thm:pac}, this means that, with probability greater than $1-\delta$ we have that each arm $a$ is removed by round $T_a$. Set $\tilde \Delta = \Delta_a\wedge \sqrt{K/H_\nu}$ if arm $a$ is removed in round $T_a$, we have that subsequently 
$$N_a(\tau) \leq \frac{8\log(c\tilde \Delta_a^{-2}\log(\tilde \Delta_a^{-2})/\delta)}{\tilde \Delta_a^2}$$
and thus on an event of probability greater than $1-\delta$ we have that
$$\tau\leq \sum_{a\in[K]}  \frac{8\log(c\tilde \Delta_a^{-2}\log(\tilde \Delta_a^{-2})/\delta)}{\tilde \Delta_a^2}\leq c'H_\nu \min_{a\in [K]}\log(c\Delta_a^{-2}\log(\Delta_a^{-2})/\delta)\;,$$
where $c>0$ is the constant term in the definition of $D_t$ and $c'>0$ is an absolute constant, which provides the result. 

\end{proof}

\subsection{Proof of Theorem \ref{thm:lucb}}

Let $R$ denote the stopping round of \bialucb, so that $\tau\le3R$,
and write $L_t=\log(8Kt^4/\delta)$.

For \bialucb, let $\mathcal G_t$ be the event that every confidence interval at round $t$ contains its true mean,
$$\cG_t := \{\forall \alpha \in G_t, \forall a\in \cA, |\hmu_{a,\alpha}^t - \mu_{a,\alpha}| \leq \beta(a,N_k(t))\}.$$
Define also the event,
$$\xi_{t} := \{ \forall \alpha \in G_t,|\hnabla_{\alpha,t}- \nabla_{\alpha}|\leq H_\nu^{-1/2}/2\}\;.
$$

 Fix 
$$T_0 = \min\left(t : t \geq cH_\nu \log(tH_\nu/\delta)\right)$$
for some absolute constant $c>8$. We note that $T_0 \leq c'H_\nu\log(c''H_\nu/\delta)$, for some constants $c',c''>0$ depending only on $c>0$. Note that for $t\geq T_0$, we have that on event $\xi_t$, $\forall \alpha \in G_t$, $\nabla_\alpha \leq H_\nu^{-1/2}$. In the following Lemma we upper bound the compliment of the intersection of $\cG_t$ and $\xi_t$ for large enough $t> T_0$.
\begin{lemma}\label{lem:lucb}
For $t>T_0$ we have that 
$$\P\left(\xi_{t}^c \cup \cG_t^c\right) \leq \frac{2\delta}{t^3}\;.$$    
\end{lemma}
\begin{proof}
We remind the reader that we write $\cE_1(H_\nu^{-1/2})$ for the $H_\nu^{-1/2}$-net on $[0,1]$. We first upper bound the probability of $\xi_t^c$. Define the event 

$$\tilde\xi_{t} := \{ \forall \alpha \in \{G_t \cap \cE_1(H_\nu^{-1/2}/8)\},|\heta_{\alpha}^t- \eta_{\alpha}|\leq H_\nu^{-1/2}/4\}\\;.
$$
Via the smoothness constraint of Assumption \ref{ass:1} and the fact that we assume $|m(x)| \leq 1$, we have that for all $\alpha \in G_t$, there exists $\tilde \alpha \in \cE_1(H_\nu^{-1/2}/8)$ such that the following holds,  
\begin{equation}\label{eq:etasmooth}
 |\heta_{\alpha}^t - \heta_{\tilde\alpha}^t| \vee |\eta_{\alpha} - \eta_{\tilde\alpha}| \leq H_\nu^{-1/2} /8
\end{equation}
and thus 
$$|\heta_{\alpha}^t - \eta_{\alpha}| \leq |\heta_{\tilde \alpha}^t - \eta_{\tilde\alpha}| + H_\nu^{-1/2}/4$$
and thus on event $\tilde \xi_t$ we have for all $\alpha \in G_t$
$$|\heta_{\alpha}^t - \eta_{\alpha}| \leq H_\nu^{-1/2}/2\;.$$
Via the reverse triangle inequality,
\begin{equation}\label{eq:rev_tri}
 |\hnabla_{\alpha,t} - \nabla_\alpha| = \big\lvert |\heta_{\alpha,1}^t - M_1| - |\eta_\alpha - M_1| \big\rvert \leq |\heta_{\alpha}^t - \eta_{\alpha}|\;.   
\end{equation}

and thus $\xi_t \subset \tilde \xi_t$ with $\P\left((\xi_{t})^c\right) \leq \P\left((\tilde\xi_{t})^c\right)$. It remains to remark that, under Assumption \ref{ass:1}, and due to the fact that in Assumption \ref{hyp:moments}, we assume $|m(x)|\leq1$, via sub gaussian concentration and a union bound, for $t \geq T_0$ we have,
\begin{equation}
\P\left((\tilde\xi_{t})^c\right) \leq 8H_\nu^{1/2}\exp\left(-c\log(tH_\nu/\delta)\right) \leq \frac{\delta}{t^3}\;.    
\end{equation}
with the constant $c>0$ in the definition of $T_0$ chosen sufficiently high. Using the same reasoning as above, as for all $i\in [K]$, $\beta(i,t) \leq t^{-1/2}$ we have also that
$$\P\left(\cG^c_t\right) \le 8K t^{1/2}\exp\left(-c\log\left(\frac{8Kt^4}{\delta}\right)\right)\leq \frac{\delta}{t^3}\;,
$$    
for sufficiently large $c\geq 0$, which provides the result. 
\end{proof}

\begin{proof}[Proof of Theorem \ref{thm:lucb}]
On $\mathcal G_t \cap \xi_t$, for $t > T_0$ if \bialucb
continues, there exists $\alpha : \nabla_\alpha \leq H_\nu^{-1/2}$ such that at least one of its two sampled arms has a confidence interval at $\alpha$ containing $z=(\mu_{1,\alpha}+\max_{a\neq 1}\mu_{a,\alpha})/2$.
For such an arm $a$
\[
\frac{\Delta_a}{2}
\le |\mu_{a,\alpha}-z|
\le 2\beta(N_i(t),t),
\qquad\text{hence}\qquad
N_a(t)\le\frac{4L_t}{\Delta_a^2}\;.
\]
Thus every continuing round on $\mathcal G_t\cap \xi_t$ can be
charged to a sampled arm whose sample count is below
this threshold.

Fix an integer $T > 2T_0$. If $\mathcal G_t \cap \xi_t$ holds throughout
$t=\lceil T/2\rceil,\ldots,T-1$, the number of continuing
rounds in this window is at most
\[
\sum_{i=1}^K
\left(\left\lfloor\frac{4L_T}{\Delta_i^2}\right\rfloor+1\right)
\le 4H_\nu L_T+K\;.
\]
As $K\le H_\nu$, by the definition of $T_0$, we have that, 
$$T_0  \geq 8H_\nu L_{T_0}\geq 4H_\nu L_{T_0}+K$$ 
and thus $\lfloor T/2\rfloor>8H_\nu L_T+K$. Consequently, survival beyond $T$ requires a confidence
failure within this late window, and via Lemma \ref{lem:lucb}
\[
\Pr(R>T)
\le \sum_{t=\lceil T/2\rceil}^{T-1}
       \frac{2\delta}{t^3}
\le \frac{8\delta}{T^2}\;.
\]
Finally, 
\[
\mathbb E[R]
\le 2T_0+8\delta
       \sum_{T=T_0}^{\infty}\frac{1}{T^2}
= c'H_\nu\log(c''H_\nu/\delta)\;. 
\]
for some constants $c',c''>0$ depending only on the absolute constant $c>8$ in the definition of $T_0$. As $\E[\tau] \leq 3\E[R]$, the result follows. 
\end{proof}

\section{Proof of Lower Bound}\label{app:LB}
\begin{proof}[Proof of Theorem \ref{thm:lb}]

We assume that for the fixed algorithm $\pi$, for all problems $\nu \in \cB$, $\P_{\nu}^\pi(\ha \neq a^*) \leq \delta$. We will denote the expectation on all samples and contexts, collected by algorithm $\pi$ on a problem $\nu$ as $E_{\nu}^\pi$, where obvious we will drop the dependency on $\pi$ from the notation. For the duration of the proof we will fix the context set $\cX = \{0,1,2,3\}$, $L=1$, $m_1(x) = x$ and the family of link functions, given as, for $\alpha \in [0,1/6]$,
$$g(\alpha,x) = \begin{cases}
1, \; \mathrm{if} \; x =0\\
1, \; \mathrm{if} \; x =1\\
1 +6\alpha, \; \mathrm{if} \; x =2\\
1 - 6\alpha , \; \mathrm{if} \; x =3
\end{cases}\;.$$ We assume that the noise distribution is a  standard gaussian. For simplicity we assume a finite context set, and therefore discrete source and target distributions, however, the proof can easily be reformulated using a continuous context set. To demonstrate the lower bound, we will define a single reference problem $\nu_1$ and a class of alternate problems, $\nu_k$, indexed by $k > 1$. The reference problems will be parameterised by $\Delta > 0$. The family of alternate problems will be parameterised by $\Delta$ and also $0<\beta < 1/6$. We will treat $\Delta$ as fixed, whereas we will optimise over the second parameter $\beta$ to achieve the lower bound. 

The reference problem $\nu_1$ is defined as follows: the target distribution $P_T$ is such that,

$$\P_{X\sim P_T}(X=0) = 2/6 \quad \P_{X\sim P_T}(X=1) = 2/6   \quad \P_{X\sim P_T}(X=2) = 1/6\quad \P_{X\sim P_T}(X=3) = 1/6$$
and the source distribution $P_S$ is equal to the target, that is $P_S = P_T$. The arm rewards $R(a,x)$ are defined as follows, 
$$\forall a \neq 1,\forall x\in \cX, \quad R(a,x) = \begin{cases}
0, \; \mathrm{if} \; x =0\\
0, \; \mathrm{if} \; x =1\\
1/2, \; \mathrm{if} \; x =2\\
1/2, \; \mathrm{if} \; x =3
\end{cases}$$
and
$$\forall x\in \cX, \quad R(1,x) = \begin{cases}
0, \; \mathrm{if} \; x =0\\
0, \; \mathrm{if} \; x =1\\
1/2, \; \mathrm{if} \; x =2\\
1/2+\Delta, \; \mathrm{if} \; x =3
\end{cases}\;.$$

We see that on problem $\nu$ the optimal arm is arm 1, with $\E_{X\sim P_T}[R(1,X)] = 1/6 +\Delta/6$ and for suboptimal arms $a\neq 1$, the expected reward is $\E_{X\sim P_T}[R(a,X)] = 1/6$. The sub-optimality gap, of an arm $a\neq 1$, under parameter $\tilde \alpha \in [0,1/6]$, is then $\Delta_{a,\tilde\alpha} = \Delta(1/6-\tilde \alpha)/6$. We also see that $\nabla_{\tilde \alpha} =6\tilde \alpha$.

We now define the class of alternate problems $\nu^k$, indexed by $k\in \{2,...,K\}$ and parameterised by $\beta \in [0,1/6]$, where we remind the reader that $K$ is the total number of arms. The target distribution, on problem $\nu^k$, written $P_{T^k}$, is such that:
$$\P_{X\sim P_{T^k}}(X=0) = 2/6 - \beta\quad \P_{X\sim P_{T^k}}(X=1) = 2/6 + \beta  \quad \P_{X\sim P_{T^k}}(X=2) = 1/6 + \beta \quad \P_{X\sim P_{T^k}}(X=3) = 1/6 - \beta\;.$$
Note that $\E_{P_T}[m(x)] = \E_{P_{T^k}}[m(x)] = 7/6$ and that the class of functions $g(\alpha,\;\cdot\;)$ remains unchanged between all problems $\nu$ and $\nu^k$. To ensure that the true link function remains within the parameterized family $g(\alpha, \;\cdot\;)$, we set the source distribution on $\nu_k$, written $P_{S^k}$, as:
$$\P_{X\sim P_{S^k}}(X=0) = 2/6 - \beta  \quad \P_{X\sim P_{S^k}}(X=1) = 2/6+ \beta  \quad \P_{X\sim P_{S^k}}(X=2) = 1/6\quad \P_{X\sim P_{S^k}}(X=3) = 1/6 \;.$$
On problem $\nu_k$ all arm rewards are identical to problem $\nu_1$, with the exception of arm $k$, where,
$$R^k(k,x) = \begin{cases}
0, \; \mathrm{if} \; x =0\\
0, \; \mathrm{if} \; x =1\\
1/2 + (1/6 - \beta)6\Delta, \; \mathrm{if} \; x =2\\
1/2, \; \mathrm{if} \; x =3
\end{cases}\;.$$

Note that
$$\E_{X\sim P_{T^k}}[R(k,X)] = (1/6  - \beta)/2 +  (1/6 + \beta)(1/2 + (1/6 - \beta)6\Delta) = (1/6 - \beta)\Delta + 1/6 + \beta(1/6 - \beta)6\Delta $$
and
$$\E_{X\sim P_{T^k}}[R(1,X)] = (1/6 + \beta)/2 + (1/6 - \beta)(1/2 + \Delta) = (1/6 - \beta)\Delta + 1/6\;,$$
thus, 
$$\E_{X\sim P_{T^k}}[R(k,X)] - \E_{X\sim P_{T^k}}[R(1,X)]> 0\;,$$
and so we have that on problem $\nu_k$, arm $k$ is optimal.


Let $Y$ denote all samples collected by the learner and let $X$ denote all contexts drawn from the reservoir. We write  $\P_{k}(Y,X)$ for the joint distribution of the contexts and samples drawn on problem $\nu^k$, with $\P_{1}(Y,X)$ the joint distribution on contexts and samples drawn from problem $\nu_1$. We have via the chain rule for divergences, 
$$\KL(\P_1(Y,X),\P_k(Y,X)) = \KL(\P_1(X),\P_k(X)) + \KL(\P_1(Y|X),\P_k(Y|X))\;.$$ 

As all contexts drawn from the reservoir are independent from one another, again using the chain rule we can write, 
$$\KL(\P_1(X),\P_k(X)) = \E_{1}[\tau] \KL(P_{S},P_{S^k})\;,$$
where $\E_{1}[\tau] $ the expected stopping time of algorithm $\pi$ on problem $\nu$, indeed note that the total number of contexts drawn from the reservoir is necessarily equal to the stopping time. As $\beta \in [0,1/6]$, we have that 
$$\kl(2/6,2/6 + \beta) \vee \kl(2/6,2/6 - \beta) \leq c\beta^2\;,$$
where $c>0$ is an absolute constant and we write $\kl(x,y)$ for the KL divergence between two Bernoulli's of means $x$ and $y$. Therefore,
$$ \KL(P_{S},P_{S^k}) \leq c\beta^2\;,$$
where $c >1$ is an absolute constant, giving 

\begin{equation}\label{eq:kl1}
\KL(\P_1(X),\P_k(X))\leq c \E_{1}[\tau] \beta^2 \;.
\end{equation}

We now turn our attention to the term $\KL(\P_1(Y|X),\P_k(Y|X))$. Let $\tau_k$ be the total number of times the learner samples arm $k$, now,

\begin{equation}\label{eq:kl2}
\KL(\P_1(Y|X),\P_k(Y|X)) \leq 36\Delta^2(1/6-\beta)^2\E_1[\tau_k] \;,
\end{equation}

Via combination of Equations \eqref{eq:kl1} and \eqref{eq:kl2} we then have that

\begin{equation}\label{eq:kl3}
\KL(\P_1(Y,X),\P_k(Y,X)) \leq 36\Delta^2(1/6-\beta)^2 + c \tau\beta^2 \;.
\end{equation}

As we assume that, for all problems $ \nu\in \cB$, $\P_{\nu}^\pi(\ha \neq a^*) \leq \delta\;,$ we have that, 
$$\frac{1}{K}\sum_{k\in [K] }\E_k[\1_{\ha=k}] \geq 1 - \delta\;,$$
where we write $\E_{k} = \E_{\nu_k}^\pi$ and $\Ind_{(\cdot)}$ is the indicator function. We now use the data processing inequality and convexity of the KL divergence to show,

\begin{align}
\kl\left(\underbrace{\frac{1}{K-1}\sum_{k=2 }^K\E_1[\1_{\ha=k}]}_{\leq \delta },\underbrace{\frac{1}{K-1}\sum_{k=2}^K\E_k[\1_{\ha=k}]}_{\geq 1-\delta }\right) &\leq \KL\left(\frac{1}{K-1}\sum_{k=2 }^K\P_1(X,Y),\frac{1}{K-1}\sum_{k=2 }^K\P_k(X,Y)\right)\\
\leq \frac{1}{K-1}\sum_{k=2 }^K&\KL\left(\P_1(X,Y),\P_k(X,Y)\right)\\
\leq \frac{1}{K-1}\sum_{k=2 }^K&c'(1/6-\beta)^2\Delta^2 \E_1[N_k] + \frac{1}{K-1}\sum_{k =2}^K  c\E_1[\tau] \beta^2\\
\leq &c'(1/6-\beta)^2\Delta^2 \E_1[\tau]/K + c\E_1[\tau]\beta^2\;.
\end{align}
where $c'>0$ is an absolute constant.

Via the initial assumption of Theorem \ref{thm:lb}, we have that $\frac{1}{K}\sum_{k>1}\E_k[\1_{\ha=k}] \geq 1 - \delta$ and $\frac{1}{K}\sum_{k>1}\E_1[\1_{\ha=k}] \leq \delta$. Thus, we can now apply Pinkser's inequality $\kl(x,y)\geq 2(x-y)^2$ to show,

$$1  -2\delta\leq \sqrt{c'(1/6-\beta)^2\Delta^2 \E_1[\tau]/K + c\E_1[\tau]\beta^2}\;.$$
Via our assumption $\delta \leq 1/8\leq (1-2^{-1/2})/2$, we then have

$$c'(1/6-\beta)^2\Delta^2 \E_1[\tau]/K + c\E_1[\tau]\beta^2 \geq1/2 \;.$$
Thus either $\E_1[\tau] \geq 2c'K(\Delta(1/6-\beta))^{-2}$ or $\E_1[\tau] \geq 2c\beta^2$. We remind the reader that on problem $\nu$, we have that $\nabla_{\alpha} = \alpha$ and for $a\neq 1$, $\Delta_{a,\alpha}  = \Delta(1/6-\alpha)$, thus either $\E_1[\tau] \geq \sum_{a=2}^K\Delta_{a,\alpha}^{2}/4$ or $\E_1[\tau] \geq\nabla_{\alpha}/(2c)$. Optimising over $\beta$ ensures that $\E_1[\tau] \geq c'H_\nu$, where $c'$ is an absolute constant, and provides the result.\end{proof}
\end{document}